\documentclass{svproc}

\usepackage[T1]{fontenc}
\usepackage{lmodern} %
\usepackage{graphicx}
\usepackage{amsmath,amssymb,amsfonts,bm}
\usepackage{booktabs}
\usepackage{multirow}
\usepackage{array}
\usepackage{url}
\usepackage{caption}
\usepackage{subcaption}
\usepackage{enumitem}
\usepackage{wrapfig}
\usepackage{pifont}
\usepackage[normalem]{ulem} %
\usepackage{float}
\usepackage{tikz}
\usepackage{hyperref}

\usepackage[dvipsnames]{xcolor} %
\usepackage{eso-pic}
\usepackage{printlen}

\usepackage{xspace}

\newcommand{\method}{DrGNN\xspace}

\newcommand{\hi}{\mathbf{h}_i}
\newcommand{\hj}{\mathbf{h}_j}
\newcommand{\eij}{\mathbf{e}_{ij}}
\newcommand{\zij}{\mathbf{z}_{ij}}

\newcommand{\bbpred}{\hat{\mathbf{b}}}

\begin{document}
\mainmatter

\title{DrGNN: Doppler-Routed Graph Neural Networks with Consistent Regression for Radar Perception}

\titlerunning{\method}

\author{ Mahmoud Ali \inst{1} \and Md. Al-Masrur Khan\inst{1} \and Lantao Liu\inst{1}}
\authorrunning{Mahmoud Ali et al.}
\tocauthor{Mahmoud Ali, Md. Al-Masrur Khan, Lantao Liu}
\institute{
Luddy School of Informatics, Computing, and Engineering,\\
Indiana University, Bloomington, IN 47408, USA\\
\email{\{alimaa, khanmdal, lantao\}@iu.edu}
}
\maketitle

\begin{abstract}
Automotive radar is robust to adverse visibility and directly measures Doppler velocity, but its point clouds are sparse, noisy, and irregular. Existing radar graph neural networks (GNNs) typically treat velocity as an ordinary node feature and apply a homogeneous message function to all edges, leaving Doppler underused as a structural cue. We propose Doppler-Routed GNN (\method), a radar graph perception model built on two radar-native priors. First, a \textit{Doppler-Coherent Router} uses relative velocity to modulate edge-wise message passing through a shared message backbone and a lightweight correction branch. Second, an \textit{Object-Consistent Regression} loss penalizes disagreement among absolute box predictions produced by radar points assigned to the same ground-truth object. These components preserve the graph construction, task heads, and post-processing pipeline of existing radar GNNs while aligning message passing and box regression with radar sensing physics and object-level perception. On RadarScenes, \method improves test mAP from $56.4\%$ to $60.4\%$ and test mF1 from $77.3\%$ to $79.1\%$, with the strongest gains on sparse vulnerable-road-user classes. These results support Doppler-conditioned message routing as an effective structural prior for radar graph perception\footnote{\textcolor{blue}{Project page with code and media at \url{https://mahmoud-a-ali.github.io/DrGNN/}}}.

\end{abstract}
\begin{figure}[!htbp]
    \centering
    \begin{subfigure}[b]{0.48\textwidth}
        \centering
        \begin{tikzpicture}
            \node[anchor=south west, inner sep=0] (img1) at (0,0) {\includegraphics[scale=0.8]{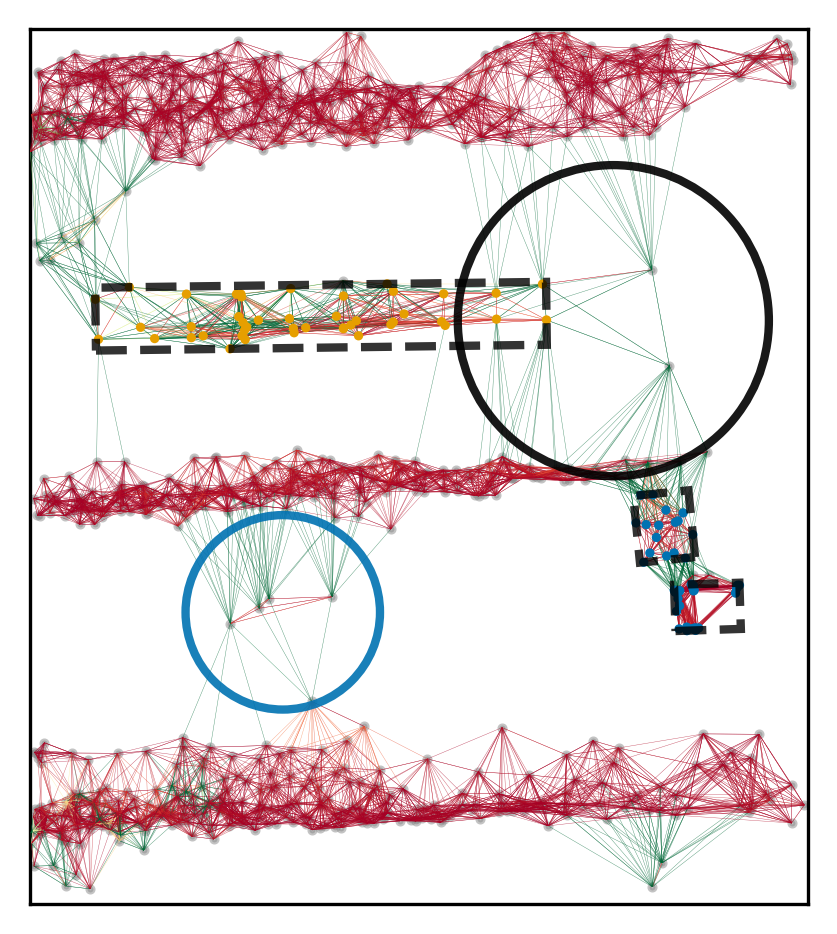}};
            
            \begin{scope}[x={(img1.south east)},y={(img1.north west)}]
                \node[text=black, font=\footnotesize\bfseries] at (0.3, 0.6) {Truck};
                \node[text=black, font=\footnotesize\bfseries] at (0.69, 0.45) {Car};
                \node[text=black, font=\footnotesize\bfseries] at (0.85, 0.3) {Car};
            \end{scope}
        \end{tikzpicture}\vspace{-0.8em}
        \caption{Physical relative velocity ($|\Delta v_{ij}|$).}
        \label{fig:f1}
    \end{subfigure}
    \hfill
    \begin{subfigure}[b]{0.48\textwidth}
        \centering
        \begin{tikzpicture}
            \node[anchor=south west, inner sep=0] (img2) at (0,0) {\includegraphics[scale=0.8]{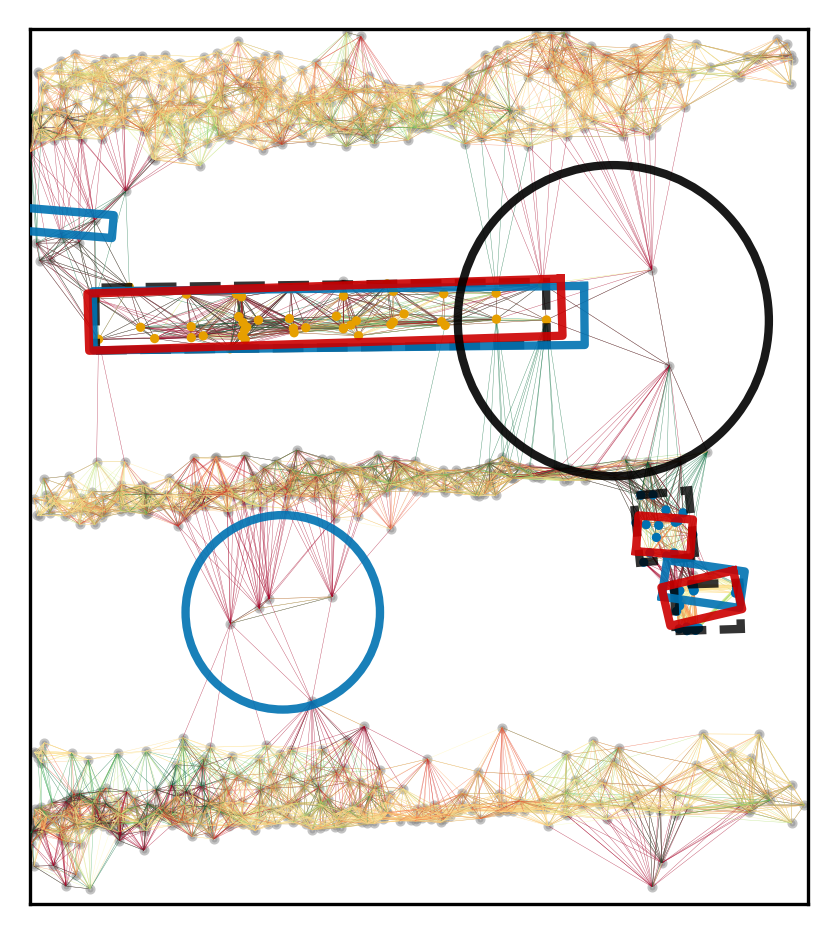}};            
        \end{tikzpicture}\vspace{-0.8em}
        \caption{Learned gate corrections ($1-g_{c}$).}
        \label{fig:f2}
    \end{subfigure}\vspace{-0.8em}
    \caption{\small Doppler-Coherent Routing (DCR). \textbf{(a)} Input graph edges colored by physical
    relative velocity with ground-truth boxes shown in dashed black. \textbf{(b)} Edges
    colored by learned gate corrections. The homogeneous baseline (blue boxes) suffers
    from spatial ambiguity, merging adjacent cars into one prediction and producing
    false positives in the top-left region. \method (red boxes) uses Doppler-gated
    messages to improve object separation and reduce spurious predictions in this
    example. {Warmer edge colors denote larger relative velocity in (a) and larger gate correction in (b).
    }}
    \vspace{-15pt}
    \label{fig:title_fig} \vspace{-1.1em}
\end{figure}

\vspace{-30pt}
\section{Introduction}
\label{sec:intro}
\vspace{-10pt}

Robust robotic perception requires sensing modalities that remain reliable when
cameras and lidars degrade under adverse weather, low-light, or long-range
textureless conditions. In such scenarios, automotive radar is highly suited
because it directly measures Doppler velocity alongside reflector position,
providing critical motion cues for distinguishing dynamic agents, static structures, and multipath clutter.
However, raw radar point clouds are sparse, irregular, noisy, and prone to ghost reflections, making dense grid-based representations potentially lossy due to the limited radar returns from single objects. These challenges are amplified in high-speed robotic settings such as autonomous racing, where large relative velocities and multipath make reliable target isolation critical for downstream planning and control.
This motivates graph-based radar perception approaches~\cite{radargnn2023,radarpointgnn2021}, where detected radar points and spatial relationships between the detections are represented as nodes and edges, respectively. Such graph formulations enable Graph Neural Networks (GNNs) to preserve the sparse 
structure while aggregating local spatial context without voxelization.
Despite this structural compatibility, existing radar GNNs leave a central question unresolved: \textit{how should Doppler motion influence the graph computation itself?} Most approaches treat velocity as a standard node attribute and apply the same message-passing function uniformly across all edges. Consequently, motion-consistent neighboring detections are processed in the same way as adjacent detections crossing object boundaries or clutter regions. %
This is physically limiting because spatial closeness does not guarantee points belong to the same object, whereas sparse returns from a single moving target remain unified by consistent motion.
Doppler velocity should therefore serve both as an input feature and as an edge-level structural prior for modulating information flow.

Building on this observation, this paper separates two design choices that are often conflated in radar graph perception: \emph{which nodes are connected} and \emph{how connected nodes exchange information}. The proposed \method preserves the spatial graph topology used by existing radar GNNs, but conditions directed edge messages on a relative velocity term computed from ego-motion-compensated, 2D-projected Doppler vectors. A lightweight, end-to-end learned Doppler-Coherent Router (DCR) maps this physical signal to a scalar gate and decomposes each edge message into a shared backbone component and a Doppler-conditioned correction(Fig.~\ref{fig:title_fig}). This adapts message passing across object--background transitions and clutter-prone neighborhoods with modest parameter growth, while leaving downstream task heads and inference unchanged.

We also address a complementary inconsistency in point-wise radar box regression. Existing radar GNNs regress an oriented bounding box independently from each foreground radar detection, so multi-reflection objects can produce inconsistent box hypotheses
despite being evaluated at the object level. To reduce this inconsistency, \method introduces an Object-Consistent Regression (OCR) loss. During training, foreground nodes assigned to the same ground-truth instance are grouped, their predicted center offsets are transformed into absolute scene-level
coordinates, and variance among the resulting same-object box predictions is penalized. This encourages coordinate and orientation consistency without adding parameters or inference-time computation.

Together, DCR and OCR instantiate a radar-native design principle: \textit{Doppler should structure how radar points exchange information, and object identity should structure how node-level predictions are regularized}. Rather than increasing model capacity, \method aligns graph computation with radar sensing physics and object-level robotic perception. Experiments on RadarScenes~\cite{radargnn2023} show that \method improves oriented object detection from (56.4\%) to (60.4\%) test mAP and semantic segmentation from (77.3\%) to (79.1\%) test mF1, with the strongest gains on sparse Vulnerable-Road-User (VRU) classes. These results support Doppler-conditioned message routing and object-consistent regression as effective priors for radar graph perception.
Furthermore, \method is evaluated on a high-speed autonomous racing radar dataset collected from an Indy Autonomous Challenge (IAC) vehicle to assess its robustness under severe multipath and high relative velocities.

\vspace{-10pt}
\section{Related Work}
\label{sec:related}
\vspace{-10pt}

Learning-based radar perception methods can be broadly grouped into point-based, grid-based, graph-based, and hybrid representations. Point-based methods operate directly on sparse radar detections and preserve the input structure~\cite{schumann2018semantic,shi2020point}. Grid-based methods voxelize or rasterize radar points into bird's-eye-view (BEV) representations, enabling convolutional detectors such as PointPillars and YOLOv3
~\cite{redmon2018yolov3,scheiner2021object,schumann2020scene}, but this discretization can lose fine structure in sparse point clouds. Graph-based methods instead preserve the unordered point structure while modeling local relationships as edges~\cite{radarpointgnn2021,radargnn2023}, making them well suited to radar scenes where objects often produce only a few irregular returns.

RadarPointGNN (RPGNN)~\cite{radarpointgnn2021} introduced graph-based radar object recognition using graph convolutions over spatially neighboring detections. Meyer et al.~\cite{meyer2021graph} further explored graph convolutional networks for radar object detection, and RadarGNN (RGNN)~\cite{radargnn2023} generalized this direction by incorporating point-pair edge features within a message-passing neural network for joint semantic segmentation and oriented box prediction. More recently, Graph Query Networks~\cite{gqn2026} introduced object-centric BEV queries for radar detection. 
Recent methods increasingly exploit context beyond isolated detections, including single-scan transformers~\cite{gaussianradartransformer}, spatiotemporal attention~\cite{stanet2024}, and inter-frame association~\cite{sira2024}. These approaches demonstrate the value of relational and temporal structure for radar perception. However, Doppler velocity is still typically treated as an input feature rather than as an explicit mechanism for shaping information flow.
Thus, Doppler may be available in the representation, but {\em it does not explicitly route messages according to motion compatibility.}

Beyond radar perception, relational GNNs~\cite{schlichtkrull2018rgcn,gat2018} and Point Transformers~\cite{zhao2021point} adapt message passing through learned relation types or attention weights. These mechanisms are general-purpose and are not directly tied to radar sensing physics. Radar edges, however, encode physical relationships involving spatial offset, radar cross section, and relative Doppler velocity. \method exploits this structure by using ego-motion-compensated relative 2D Doppler velocity as a continuous routing signal. The proposed DCR modulates messages on existing spatial edges through a shared backbone and lightweight correction branch, incorporating Doppler as a structural prior without changing graph topology. 
{In this view, DCR is a radar-specific instance of gated, edge-conditioned message passing; its novelty lies in the physically grounded Doppler conditioning cue rather than in a new graph operator.}

Radar graph detectors commonly predict boxes from individual foreground points, which can produce inconsistent hypotheses for multi-reflection objects. Although existing consistency regularizers~\cite{scnet2021} and temporal association models~\cite{sira2024} improve object continuity, they do not directly penalize within-object variance among same-instance box predictions. Our proposed OCR addresses this gap by introducing a parameter-free consistency loss that encourages compatible absolute boxes.
Our design is complementary to RGNN's transformation-aware coordinate representation, \method retains its graph construction, backbone, task heads, and inference pipeline, while adding Doppler-conditioned message routing and object-consistent regression.

\vspace{-10pt}
\section{Background: Radar GNNs}
\label{sec:background}
\vspace{-10pt}
A radar scene is modeled as a graph
\(\mathcal{G}=(\mathcal{V},\mathcal{E})\), where each node
\(v_i\in\mathcal{V}\) corresponds to a radar reflection, and each edge
\(e_{ij}\in\mathcal{E}\) connects nearby detections \(v_i\) and \(v_j\).
Node features encode radar measurements such as position,
velocity, radar cross section (RCS), timestamp, and auxiliary graph features, while
each edge \(e_{ij}=(i, j)\) is associated with an edge-feature vector
\(\mathbf{e}_{ij}\) encoding pairwise relations between neighboring detections.
RPGNN~\cite{radarpointgnn2021} introduced a graph-based radar object-recognition pipeline by
constructing a graph over spatially proximal radar detections and applying graph
convolutions to produce contextualized point embeddings, where the edge feature is constructed as
\vspace{-5pt}
\begin{equation}
    \mathbf{e}_{ij}
    \leftarrow
    f(\mathbf{x}_j-\mathbf{x}_i,\mathbf{m}_j),
    \label{eq:rpg-edge}
    \vspace{-5pt}
\end{equation}
where \(\mathbf{x}_j-\mathbf{x}_i\) is the relative position between the
transmitting point \(v_j\) and receiving point \(v_i\), and \(\mathbf{m}_j\) is
the embedding of the transmitting point. Because the operation depends on
relative rather than absolute position, it is translation invariant with respect
to global shifts in the spatial coordinates.
The embedding of point \(v_i\) is then updated by pooling the incoming edge
features and applying a learned update function:
\vspace{-5pt}
\begin{equation}
    \mathbf{m}_i
    \leftarrow
    g\left(
    \rho\left(
    \{\mathbf{e}_{ij}\mid j:(i,j)\in\mathcal{E}\}
    \right),
    \mathbf{m}_i
    \right)
    +
    \mathbf{m}_i ,
    \label{eq:rpg-update}
\end{equation}
where \(\rho(\cdot)\) is a permutation-invariant pooling operator, implemented
as max pooling, while \(f(\cdot)\) in Eq.~\eqref{eq:rpg-edge} and
\(g(\cdot)\) in Eq.~\eqref{eq:rpg-update} are MLPs.
The residual connection preserves the previous point embedding and improves
optimization. This formulation extracts local patterns from unstructured radar
point clouds by applying learned operations over graph edges.

\begin{figure}[t]
\centering %
\includegraphics[scale=0.62]{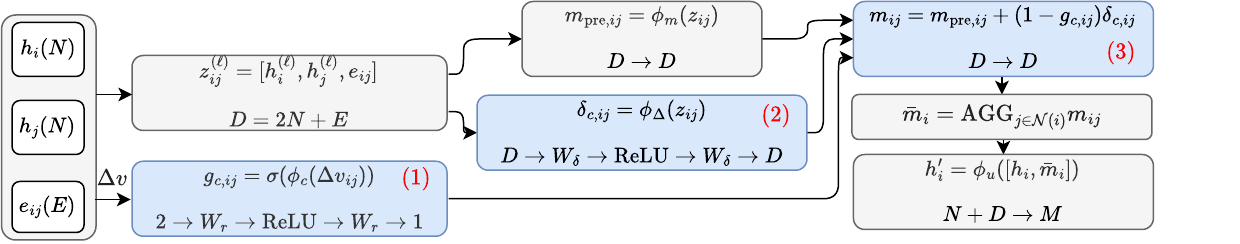} \vspace{-15pt} 
\caption{\small DCR within the MPNN edge-update pipeline. Gray blocks
denote the standard MPNN operations: input construction, shared backbone
message computation, neighborhood aggregation, and node update. DCR adds three blue components: \textcolor{red}{(1)} maps ego-motion-compensated Doppler velocity
\(\Delta \mathbf{v}_{ij}\)  to an edge-wise coherence gate
\(g_{c,ij}\); \textcolor{red}{(2)} predicts a relation-aware
correction \(\delta_{c,ij}\) from the edge representation; and \textcolor{red}{(3)} adds gated
correction to the shared backbone message before neighborhood
aggregation.
}
\label{fig:router} \vspace{-20pt}
\end{figure}

RGNN~\cite{radargnn2023} builds on this graph-based idea but replaces the RPGNN graph
convolution with a more general Message-Passing Neural Network (MPNN) layer.
For the RGNN layer, let \(\hi^{(\ell)}\) denote the hidden feature of node
\(v_i\) at layer \(\ell\), \(\zij^{(\ell)}\) denote the edge-message input,
and \(m_{ij}^{(\ell)}\) denote the message sent from node \(v_j\) to node
\(v_i\). Instead of constructing the edge message only from relative position and
the sender embedding, RGNN uses the receiver feature, sender feature, and arbitrary edge features:
\vspace{-5pt}
\begin{align}
    \zij^{(\ell)}
    &=
    [\hi^{(\ell)},\hj^{(\ell)},\eij], \label{eq:baseline-z}\\
    m_{ij}^{(\ell)}
    &=
    \phi_m^{(\ell)}(\zij^{(\ell)}), \label{eq:baseline-msg}\\
    \bar{{m}}_i^{(\ell)}
    &=
    \operatorname{AGG}_{j\in\mathcal{N}(i)}
    m_{ij}^{(\ell)}, \label{eq:baseline-agg}\\
    \hi^{(\ell+1)}
    &=
    \phi_u^{(\ell)}
    \left(
    [\hi^{(\ell)},\bar{{m}}_i^{(\ell)}]
    \right), \label{eq:baseline-upd}
    \vspace{-10pt}
\end{align}
where \(\phi_m^{(\ell)}\) is a shared message MLP,
\(\phi_u^{(\ell)}\) is a node-update MLP, and
\(\operatorname{AGG}\) is a permutation-invariant aggregation operator.
This formulation generalizes RPGNN by allowing arbitrary edge features -- point-pair geometry, velocity, or RCS -- and by allowing layer-wise dimensionality changes.
The gray blocks in Fig.~\ref{fig:router} illustrate this baseline
MPNN edge-update flow.
The resulting contextualized node embeddings are used in a multi-task perception
pipeline with separate heads for point-wise semantic segmentation and node-wise
oriented box regression. 
Although RGNN generalizes RPGNN, its message operator remains homogeneous, where
the same \(\phi_m^{(\ell)}\) is applied to all edges, treating velocity-coherent
and motion-incompatible neighborhoods with the same message function.

\vspace{-15pt}
\section{Method}
\label{sec:method}
\vspace{-7pt}
The proposed \method makes radar graph message passing motion-aware by using relative Doppler-derived velocity not merely as a feature, but as an edge-level routing signal.
The graph topology remains unchanged, but the message operator becomes
velocity-coherent where connected detections with compatible motion can exchange
information differently from edges crossing object--object, object--background,
or clutter-prone neighborhoods. This architectural change is local to the edge
message function in Eq.~\eqref{eq:baseline-msg}; instead of applying a single
homogeneous MLP to all edges, \method modulates each edge message update using
Doppler-derived relative velocity.
\method performs joint radar object detection and semantic segmentation where a semantic head predicts a class label for each radar detection, while a detection head regresses a node-relative oriented box for each foreground detection.
\vspace{-10pt}
\subsection{Doppler-Coherent Router (DCR)}
\label{sec:velocity-router}
 \vspace{-5pt}
For each directed edge \((i,j)\), we follow the MPNN formulation in Eq.~\eqref{eq:baseline-z} and additionally construct an ego-motion-compensated Doppler cue for routing. Specifically, the compensated radial velocity \(v_{r,i}^{\mathrm{comp}}\) is projected into the vehicle coordinate frame as
\vspace{-5pt}
\[
    \mathbf{v}_{i}^{\mathrm{comp}}
    =
    v_{r,i}^{\mathrm{comp}}
    \begin{bmatrix}
    \cos(\alpha_i+\psi_{s_i})\\
    \sin(\alpha_i+\psi_{s_i})
    \end{bmatrix},
\]
where \(\alpha_i\) is the azimuth of detected point \(i\), and \(\psi_{s_i}\) is the yaw angle of its radar sensor with respect to the vehicle frame.
DCR uses the relative compensated velocity \(\Delta \mathbf{v}_{ij}=\mathbf{v}_{j}^{\mathrm{comp}}-\mathbf{v}_{i}^{\mathrm{comp}}\) as a learned motion-compatibility cue. Ego-motion compensation reduces apparent background motion, but moving objects, multipath, and noisy returns can still produce line-of-sight-dependent or misleading Doppler signatures. Therefore, \(\Delta\mathbf{v}_{ij}\) is not used as a hard association rule and does not alter the graph topology; instead, it conditions message passing along existing edges through a gate learned end-to-end. The edge message is still computed from the full representation \(\zij^{(\ell)}\), allowing Doppler contrast and local geometric context to jointly influence message passing.
DCR consists of three components, marked as blocks \textcolor{red}{(1)--(3)} in Fig.~\ref{fig:router}.

\vspace{-10pt}
\subsubsection{Velocity-Coherence Gate.} A lightweight routing MLP maps the relative velocity to an edge-wise scalar gate:
\begin{equation}
    g_{c,ij}^{(\ell)}
    =
    \sigma
    \left(
    \phi_c^{(\ell)}(\Delta \mathbf{v}_{ij})
    \right),
    \qquad
    g_{c,ij}^{(\ell)}\in[0,1].
    \label{eq:coherence-gate}
    \vspace{-5pt}
\end{equation}
The gate is learned end-to-end as a motion-compatibility coefficient rather than
as a static/dynamic classifier. Large values keep the edge message closer to the
shared backbone, whereas small values increase the contribution of the
Doppler-conditioned correction.
\vspace{-10pt}
\subsubsection{Relative-Motion Coherence Correction.}
DCR first computes a shared backbone message for each edge,
\begin{equation}
    \vspace{-5pt}
    {m}_{\mathrm{pre},ij}^{(\ell)}
    =
    \phi_m^{(\ell)}(\zij^{(\ell)}).
    \label{eq:shared-message}
\end{equation}
This shared message provides a common edge representation across all
neighborhoods. DCR then augments it with a lightweight Doppler-conditioned MLP
correction branch,
\vspace{-10pt}
\begin{equation}
    \vspace{-5pt}
    \boldsymbol{\delta}_{c,ij}^{(\ell)}
    =
    \phi_{\Delta}^{(\ell)}(\zij^{(\ell)}).
    \label{eq:coherence-correction}
\end{equation}
The correction branch gives the layer a relation-aware pathway whose contribution is controlled by the Doppler-conditioned gate. This preserves
a shared message backbone while allowing relative-motion cues to adapt edge
messages without replacing the backbone with an independent
relation-specific network.
\vspace{-10pt}
\subsubsection{Gated Message Embedding.}The final edge message \({m}_{ij}^{(\ell)}\) combines the shared backbone \({m}_{\mathrm{pre},ij}^{(\ell)}\) with the gated correction \(\boldsymbol{\delta}_{c,ij}^{(\ell)}\), 
\begin{equation}
    m_{ij}^{(\ell)}
    =
    {m}_{\mathrm{pre},ij}^{(\ell)}
    +
    \left(
    1-g_{c,ij}^{(\ell)}
    \right)
    \boldsymbol{\delta}_{c,ij}^{(\ell)},
    \label{eq:shared-delta-router}
    \vspace{-10pt}
\end{equation}
where \(g_{c,ij}^{(\ell)}\rightarrow 1\) means the message stays close to the shared backbone \({m}_{\mathrm{pre},ij}^{(\ell)}\), and \(g_{c,ij}^{(\ell)}\rightarrow 0\) means stronger correction \(\boldsymbol{\delta}_{c,ij}^{(\ell)}\) is applied. Since \(g_{c,ij}^{(\ell)}\) is learned from \(\Delta\mathbf{v}_{ij}\), the layer can adapt messages to relative-motion patterns without imposing a hand-crafted Doppler-coherence rule.
Aggregation and node update are then performed
unchanged using Eqs.~\eqref{eq:baseline-agg}--\eqref{eq:baseline-upd}. This
design can be interpreted as a residual, relation-aware message-passing layer:
the shared backbone provides a common edge embedding for all neighborhoods,
while the Doppler-conditioned correction adapts the message based on the relative
velocity.

\vspace{-10pt}
\subsection{Task Heads: Object Detection and Semantic Segmentation}
\vspace{-5pt}
\label{sec:task-heads}
The object detection head predicts a node-relative oriented box for
each foreground detection, $\bbpred_i=(\hat b_i^x,\hat b_i^y,\hat l_i,\hat w_i,\hat\phi_i),$
where \(\hat b_i^x\) and \(\hat b_i^y\) denote the box-center offset from the
radar point, \(\hat l_i\) and \(\hat w_i\) denote the box size, and
\(\hat\phi_i\) denotes the orientation channel used for box regression. Because
the oriented boxes in RadarScenes are derived as minimum enclosing rectangles
over sparse radar reflections, their orientation has a natural \(180^\circ\)
symmetry: rotating a rectangle by \(\pi\) yields the same physical box. The detection head is trained to regress a wrap-aware surrogate
orientation variable \(\hat\phi_i\), implemented as a shifted-angle sine
encoding, which provides a continuous target across the angular boundary and
avoids discontinuities that can destabilize box-regression optimization.
During decoding and evaluation, the physical yaw \(\hat\theta_i\) is recovered
from this surrogate representation, and the boxes are converted
to absolute coordinates.
{The semantic segmentation head maps each node embedding through an MLP followed by a softmax to a per-point class distribution over the foreground categories and the background class.}

\vspace{-10pt}
\subsection{Object-Consistent Regression Loss (OCR)}
\label{sec:consistency}

Although the detection head predicts one box per foreground radar point, final
detections are evaluated after object-level post-processing. Thus, an object
represented by multiple radar detections can produce several box hypotheses for
the same physical object, while standard node-wise regression supervises these
predictions independently. To reduce this inconsistency, 
OCR loss, \(\mathcal{L}_{\mathrm{cons}}\), encourages same-object radar points to produce compatible absolute box estimates.

Let \(\mathcal{S}\) denote the set of foreground nodes associated with the same
ground-truth object in a graph. For each node \(i\in\mathcal{S}\), we map the
predicted node-relative box parameters to an absolute scene-level representation
by adding the node position \(\mathbf{p}_i=(x_i,y_i)\) to the predicted center
offsets:
\begin{equation}
\tilde{\mathbf{b}}_i
=
\bigl(
x_i+\hat b_i^x,\;
y_i+\hat b_i^y,\;
\hat l_i,\;
\hat w_i,\;
\hat \phi_i
\bigr)\in\mathbb{R}^{5}.
\end{equation}
The fifth coordinate \(\hat\phi_i\) is the same wrap-aware surrogate orientation
used by the box-regression target in Sec.~\ref{sec:task-heads}. Therefore, the
consistency penalty is applied in the same continuous box space used for
training.
For each object group with \(|\mathcal{S}|\ge 2\), we define the object-level
consistency penalty as the mean coordinate-wise variance of the absolute box
predictions:
\begin{equation}
\mathcal{L}_{\mathrm{cons}}(\mathcal{S})
=
\frac{1}{5}\sum_{d=1}^{5}
\operatorname{Var}_{i\in\mathcal{S}}
\left[
\tilde{\mathbf{b}}_{i,d}
\right].
\end{equation}
Let \(\mathbb{S}\) be the set of valid object groups in a mini-batch. The final
consistency loss is the average over groups:
\begin{equation}
\mathcal{L}_{\mathrm{cons}}
=
\frac{1}{|\mathbb{S}|}
\sum_{\mathcal{S}\in\mathbb{S}}
\mathcal{L}_{\mathrm{cons}}(\mathcal{S}).
\end{equation}
If no valid group is present in a batch, we set
\(\mathcal{L}_{\mathrm{cons}}=0\).
This regularizer introduces no additional trainable parameters and is applied
only during training.

\vspace{-10pt}
\subsection{Training Objective}
\label{sec:training-objective}
The model is trained with the same multi-task supervision used in prior radar
GNN detectors~\cite{radargnn2023}, augmented with the proposed
object-consistency term.
Let \(N\) denote the number of nodes in a batch and let
\(\mathcal{F}=\{i:y_i\neq y_{\mathrm{bg}}\}\) be the set of foreground nodes{, where \(y_{\mathrm{bg}}\) is the background label}.
The semantic segmentation branch is supervised over all nodes using a
class-weighted cross-entropy loss~\cite{radarpointgnn2021},
\begin{equation}
    \mathcal{L}_{\mathrm{seg}}
    =
    -\frac{1}{N}
    \sum_{i=1}^{N}
    w_{y_i}
    \log \pi_{i,y_i},
\end{equation}
where \(\pi_{i,y_i}\) is the predicted softmax probability of the ground-truth
class and \(w_{y_i}\) is the corresponding class weight.
The object detection branch is supervised only on foreground nodes using a
Huber box-regression loss~\cite{huber1992robust},
\begin{equation}
    \mathcal{L}_{\mathrm{box}}
    =
    \frac{1}{5|\mathcal{F}|}
    \sum_{i\in\mathcal{F}}
    \sum_{d=1}^{5}
    \rho_{h}
    \left(
    \hat b_{i,d}-b_{i,d}
    \right),
\end{equation}
where \(\rho_h(\cdot)\) is the Huber penalty with threshold \(1\), and
\(\hat{\mathbf{b}}_i,b_i\in\mathbb{R}^{5}\) denote the predicted and
ground-truth node-relative boxes. If a batch contains no foreground nodes, this
term is set to zero.
The final training loss is
\begin{equation}
    \mathcal{L}
    =
    \alpha \mathcal{L}_{\mathrm{seg}}
    +
    \beta \mathcal{L}_{\mathrm{box}}
    +
    \gamma \mathcal{L}_{\mathrm{cons}}.
    \label{eq:training-objective}
\end{equation}
where \(\alpha\), \(\beta\), and \(\gamma\) are weighting factors.
Weight decay is applied as \(L_2\) regularization with
strength \(5\times10^{-6}\)~\cite{radarpointgnn2021}. 

\section{Experiments}
\label{sec:experiments}
\vspace{-8pt}

\subsection{Datasets}
\vspace{-5pt}
\textbf{RadarScenes Benchmark.} We evaluate \method primarily on RadarScenes~\cite{radarscenes}, a real-world automotive radar point-cloud dataset comprising diverse urban driving scenarios. Each radar point is defined by its spatial coordinates $(x,y)$, target velocities $(v_x, v_y)$, RCS, and timestamp $t$. Following standard protocols, we adhere to the established preprocessing, deterministic splits (64\% training, 16\% validation, and 20\% test), and class mapping paradigms~\cite{scheiner2021object}. 
The dataset provides point-wise semantic and instance annotations, while bounding boxes are procedurally derived as BEV minimum enclosing rectangles over the instance points. Our evaluation spans five primary foreground categories: pedestrian (\textit{ped}), pedestrian group (\textit{grp}), two-wheeler (\textit{tw}), car, and large vehicle/truck (\textit{trk}).

\noindent \textbf{IAC Racing Radar Adaptation.}
To assess the robustness of the \method architecture in an extreme radar sensing regime, we use a custom racing dataset collected from a full-scale IAC race car~\cite{jardali2025zero}. The dataset {is captured from a single front-mounted automotive radar (Continental ARS540 4D radar), and} is characterized by higher relative velocities compared to RadarScences and severe multipath effects. The ego vehicle's radar data is  synchronized with the opponent vehicle's precise telemetry to automatically generate ground-truth oriented bounding boxes. Radar points inside the opponent bounding box are labeled as car, while all remaining points are labeled as background.
The dataset contains 6,471 positive frames and 3,618 negative frames, partitioned into an 80/20 train/validation split. Fig.~\ref{fig:racing-sample} shows a representative radar racing sample. 
Although this dataset has a simpler class structure than RadarScenes, it provides a distinct out-of-domain stress test under high-speed and multipath-rich conditions. 
{Evaluation on IAC dataset follows the RadarScenes protocol, reporting oriented-box mAP and car-class F1 at an IoU threshold of 0.3.}

\vspace{-10pt}
\subsection{Implementation Details and Evaluation Protocol}
\label{sec:implementation-details}
\vspace{-5pt}
Regarding input representation, for the RadarScenes dataset, the model input is generated by accumulating radar point clouds over a 500 ms time window and cropping the accumulated point cloud to a $100\,\mathrm{m} \times 100\,\mathrm{m}$ area. For adaptation to the racing dataset, each scan is represented as a single-frame kNN graph using RadarScenes-compatible node and edge features.
The model is optimized using a multi-task objective governed by the overall loss function in Eq.~\eqref{eq:training-objective}, with coefficients set to $\alpha=1$, $\beta=0.5$, and $\gamma=0.1$. Training is conducted on an NVIDIA L40S GPU for 40 epochs using an initial learning rate of $10^{-3}$, an exponential learning-rate decay factor of $0.95$, and an $L_2$ weight decay of $5\times10^{-6}$. 
{All model-selection choices---the DCR hidden widths \(W_{g_c}\) and \(W_{\delta_c}\), the consistency weight \(\gamma\), and the backbone architecture---were fixed on the validation split.}
We employ early stopping based on the epoch loss evaluated on the validation set. Structurally, the network follows a funnel architecture of [224, 224, 128, 64, 32]. All statistical performance results report the mean and standard deviation over 3 random seed initializations. 
For inference, \method achieves a throughput of 54 graphs per second (GPS) on RadarScenes and 368 GPS on the racing dataset using the same NVIDIA L40S GPU.

\vspace{-10pt}
\subsection{Evaluation Protocol and Baselines}
\noindent \textbf{{Tasks and Metrics.}}
\method jointly addresses oriented object detection and semantic segmentation. The detection head predicts oriented bounding boxes for the identified foreground instances. Detection quality is evaluated using mean average precision (mAP), following the RadarScenes protocol in~\cite{scheiner2021object}, at an Intersection-over-Union (IoU) threshold of 0.3. We also report class-specific Average Precision (AP) for the five detection classes. All metrics are reported as percentages. The model predicts a specific semantic class for each individual radar detection, with segmentation quality measured by the macro-averaged F1 score (mF1).

\noindent \textbf{Baselines.} We evaluate \method against a curated set of prominent radar perception architectures. For the joint tasks, we primarily contrast against RGNN~\cite{radargnn2023}, representing the baseline in homogeneous message-passing graph structures, and RPGNN~\cite{radarpointgnn2021}, the foundational graph-convolutional predecessor. For object detection, we also compare against grid-based models such as PointPillars and YOLOv3~\cite{scheiner2021object}. 
For semantic segmentation, we compare against point-based and sequential methods, including PointNet++, R-PointNet++, LSTM, and the recent STA~\cite{schumann2017comparison,schumann2018semantic,schumann2020scene,stanet2024}.
Structural variants and component analyses are deferred to the dedicated ablation studies section.

\begin{figure}[t]
    \centering
    \includegraphics[height=3.7cm,keepaspectratio]{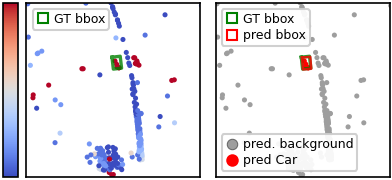}
    \hfill
    \includegraphics[width=0.32\textwidth,height=3.65cm]{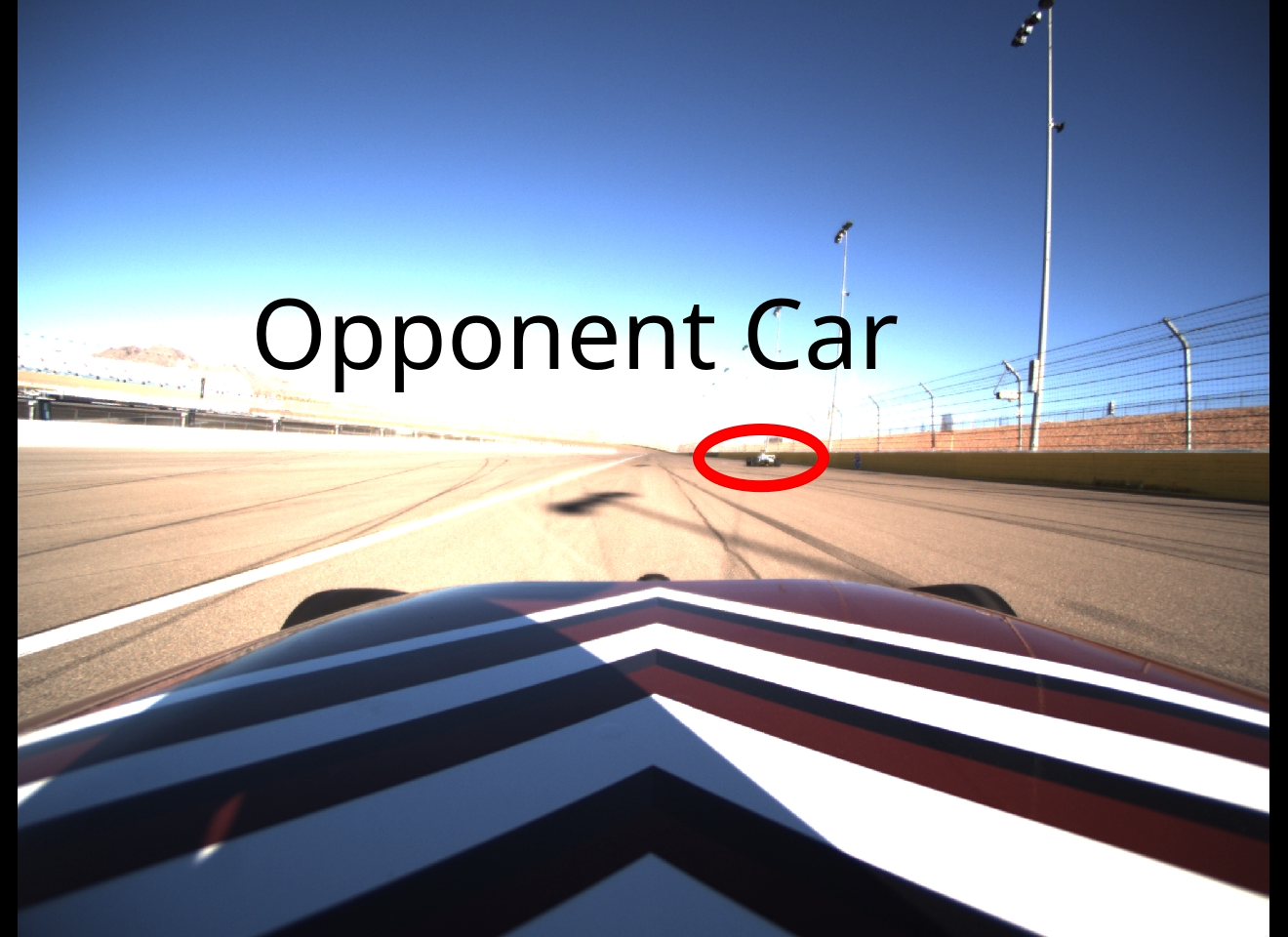}
    \vspace{-1.0em}
    \caption{
    Qualitative example from the racing dataset. 
    (left) Raw radar point cloud colored by radial velocity; 
    (middle) predicted and ground-truth car bounding boxes together with point-wise semantic predictions (car vs.\ background); 
    (right) corresponding front-camera image with the target opponent car highlighted.}
    \label{fig:racing-sample}
    \vspace{-1.5em}
\end{figure}
\vspace{-10pt}
\section{Results}
\label{sec:results}
\subsection{Object Detection Results}
\label{sec:object-detection-results}
\begin{figure*}[t]
    \centering
    \begin{minipage}[t]{0.75\textwidth}
        \vspace{0pt}
        \centering
        \captionof{table}{Object detection performance on RadarScenes.}
        \label{tab:radarscenes_detection_comparison}
        \scriptsize
        \setlength{\tabcolsep}{4.0pt}
        \renewcommand{\arraystretch}{1.05}
        \begin{tabular}{llrrrrrr}
        \toprule
        Method & Split & AP$_{\mathrm{ped}}$ & AP$_{\mathrm{grp}}$ &
        AP$_{\mathrm{tw}}$ & AP$_{\mathrm{car}}$ &
        AP$_{\mathrm{trk}}$ & mAP$\uparrow$ \\
        \midrule
        PointPillars~\cite{scheiner2021object}
        & val. & 11.2 & 22.5 & 38.8 & 54.2 & 53.7 & 36.1 \\
        YOLOv3~\cite{scheiner2021object}
        & val. & \underline{34.4} & 55.7 & 57.4 & 70.2 & 61.9 & 55.9 \\
        RPGNN~\cite{radarpointgnn2021}
        & val. & 34.0 & \underline{60.3} & $\mathbf{67.5}$ &
        \underline{75.8} & 69.6 & \underline{61.4} \\
        RGNN~\cite{radargnn2023}
        & val. & 32.6 & 59.3 & 64.2 & 73.9 &
        \underline{70.5} & 60.1 \\
        \method
        & val. & $\mathbf{39.7}$ & $\mathbf{62.9}$ &
        \underline{66.4} & $\mathbf{77.7}$ &
        $\mathbf{73.1}$ & $\mathbf{64.0}$ \\
        \midrule
        RPGNN~\cite{radarpointgnn2021}
        & test & \underline{33.1} & \underline{56.2} &
        \underline{62.0} & \underline{73.7} & 56.9 & \underline{56.4} \\
        RGNN~\cite{radargnn2023}
        & test & 32.7 & \underline{56.2} & 60.0 &
        73.5 & \underline{59.4} & 56.3 \\
        \method
        & test & $\mathbf{39.6}$ & $\mathbf{59.8}$ &
        $\mathbf{63.6}$ & $\mathbf{76.4}$ &
        $\mathbf{62.9}$ & $\mathbf{60.4}$ \\
        \bottomrule
        \end{tabular}
    \end{minipage}
    \hfill
    \begin{minipage}[t]{0.22\textwidth}
        \vspace{0pt}
        \centering
        \includegraphics[width=\linewidth]{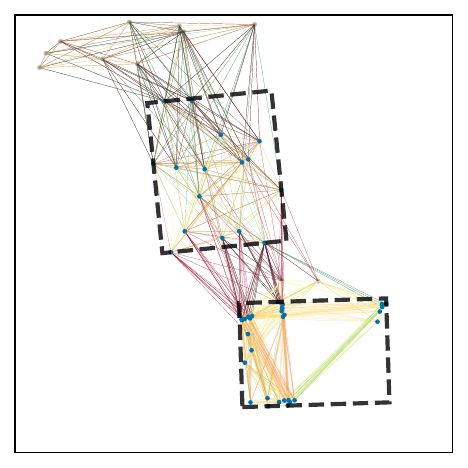}
        \vspace{-2.0em}
        \captionof{figure}{Zoomed view of the two cars in Fig.~\ref{fig:title_fig}.}
        \label{fig:correction-zoom}
    \end{minipage}
    \vspace{-20pt}
\end{figure*}

Table~\ref{tab:radarscenes_detection_comparison} compares object detection performance on the RadarScenes validation and test sets. On the validation set, \method achieves the highest mAP of 64.0\%, outperforming RGNN (60.1\%) and RPGNN (61.4\%) by 3.9 and 2.6 percentage points, respectively. \method obtains the best AP on four out of five classes; the only exception is the two-wheeler class, where RPGNN performs best and \method is second-best. On the test set, \method achieves the best AP across all five detection classes, improving the overall mAP to 60.4\% compared with 56.3\% for RGNN and 56.4\% for RPGNN. The largest class-wise gain is observed for pedestrians, where \method improves AP by 6.9 percentage points over RGNN and 6.5 percentage points over RPGNN. This improvement is particularly important because pedestrians are sparse vulnerable-road-user targets that are difficult to localize in radar point clouds.

The circled regions in Fig.~\ref{fig:title_fig} highlight ambiguous radar
neighborhoods where spatial proximity alone connects object returns with
multipath or background points. In the black-circled region, noisy multipath
points exhibit relative-velocity patterns similar to the truck returns. The
blue-circled region shows a small ghost cluster on the opposite side of the road,
consistent with a possible multipath reflection from the truck across the road
divider.
The learned DCR gate reduces the influence of such ambiguous edges while preserving object-level structure. Fig.~\ref{fig:correction-zoom} further shows that DCR performs contextual routing rather than naive velocity thresholding: the learned corrections help separate the two adjacent cars and reduce feature bleeding across object boundaries. In addition, Fig.~\ref{fig:g3698_consistency} illustrates the effect of OCR, which encourages radar points associated with the same object to produce more consistent absolute bounding-box predictions than the baseline.

Finally, these improvements in object-level reasoning transfer to the racing scenario. When fine-tuned on the IAC racing dataset, \method achieves 90.9\% AP, outperforming the RGNN baseline at 88.4\% AP. This result suggests that Doppler-routed message passing helps separate the true moving opponent from high-velocity ghost returns without relying on explicit track boundaries. Although multipath ghost reflections exhibit similar Doppler velocities to the true car, see Fig.~\ref{fig:racing-sample}-left, the right panel shows that \method suppresses these ghost returns and predicts an accurate oriented bounding box.

These qualitative illustrations and quantitative improvements support the
proposed design principles: DCR and OCR improve relational reasoning in sparse
radar scenes. By modulating messages through an end-to-end learnable gate
conditioned on relative velocity, DrGNN can better handle motion ambiguity at
object boundaries and reduce the effect of spurious geometric connections. This
encourages sparse, multi-return objects to form more coherent object-level
representations.

\vspace{-10pt}
\subsection{Semantic Segmentation Results}
\label{sec:semantic-segmentation-results}

\begin{figure}[t]
\centering
\begin{subfigure}[t]{0.49\textwidth}
    \vspace{0pt}
    \centering
    \scriptsize
    \setlength{\tabcolsep}{6pt}
    \renewcommand{\arraystretch}{1.05}
    \begin{tabular}{llc}
        \toprule
        Method & Task & $mF1$ \\
        \midrule
        YOLOv3~\cite{scheiner2021object}        & D   & 53.04 \\
        PointPillars~\cite{scheiner2021object}   & D   & 47.62 \\
        PointPillars++~\cite{scheiner2021object}  & D   & \textbf{53.91} \\
        \midrule
        PointNet++~\cite{schumann2018semantic} & S & 74.25 \\
        R-PointNet++~\cite{schumann2020scene} & S & 75.04 \\
        GRT~\cite{gaussianradartransformer} & S & 74.40 \\
        Point Transformer~\cite{zhao2021point} & S & 75.40 \\
        STA~\cite{stanet2024} & S & \textbf{81.20} \\
        \midrule
        RPGNN~\cite{radarpointgnn2021} & D+S & 77.30 \\
        RGNN~\cite{radargnn2023} & D+S & 76.90 \\
        \textbf{Ours} & D+S & \textbf{79.10} \\
        \bottomrule
    \end{tabular}
\end{subfigure}
\hfill
\begin{subfigure}[t]{0.47\textwidth}
    \vspace{0pt}
    \centering
    \includegraphics[scale=0.6]{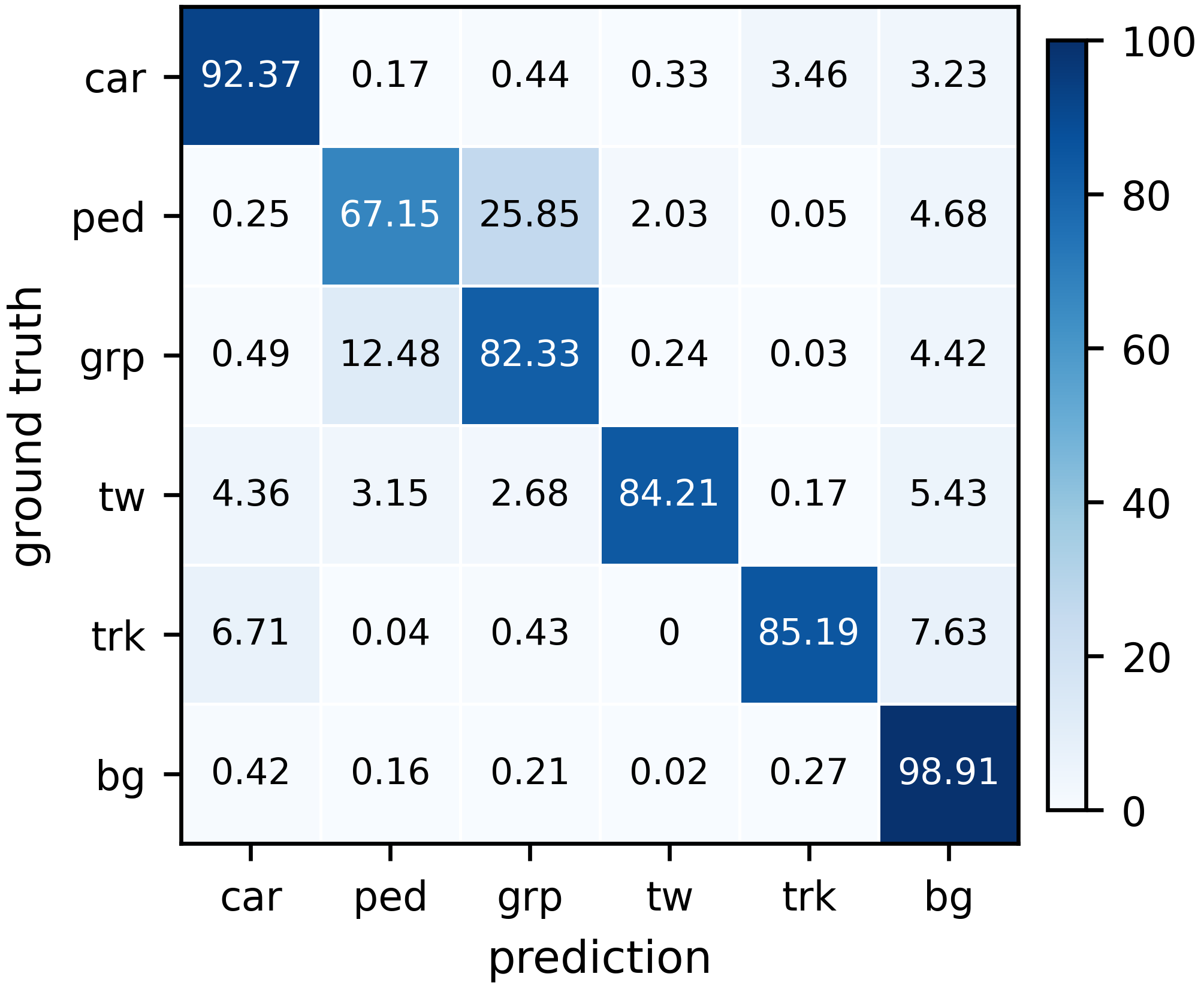}
\end{subfigure} \vspace{-10pt}
\caption{\small Semantic segmentation performance on the RadarScenes test set. Left: mF1 score. Right: normalized confusion matrix for \method. (D:Detection, S:Segmentation)} \vspace{-15pt}
\label{fig:semantic_segmentation_results}
\end{figure}

The table in Fig.~\ref{fig:semantic_segmentation_results} shows that among joint multi-task methods, \method achieves the best mF1 (\(79.1\%\)), improving over RPGNN (\(77.3\%\)) and RGNN (\(76.9\%\)). For detection-only pipelines, point-wise mF1 is obtained by projecting detected objects back onto radar points, so it reflects the semantic quality induced by detections rather than a direct segmentation head. Compared with specialized segmentation-only models, \method is second only to the recent STA~\cite{stanet2024}, while performing both oriented object detection and semantic segmentation with \(1.46\)M parameters, compared with \(7.36\)M parameters for STA. 
Fig.~\ref{fig:semantic_segmentation_results} shows \method's normalized confusion matrix, compared with RPGNN and RGNN\footnote{The confusion matrix for the RGNN baseline can be found in their original paper~\cite{radargnn2023}.}, \method improves the foreground-class diagonal entries and reduces off-diagonal confusion. This suggests better class separation in sparse radar neighborhoods, where geometric proximity alone can be ambiguous.

Beyond the quantitative gains, these results suggest that Doppler-conditioned routing improves contextual feature aggregation. In sparse and cluttered radar neighborhoods, geometric proximity can create connections between motion-incompatible points, leading to semantic ambiguity. \method mitigates this effect by reducing semantically inconsistent message propagation across object-background boundaries. As a result, the network achieves improved foreground-background separation and clutter suppression, particularly in regions with weak geometric associations. This foreground-background separation also transfers to the racing scenario. On the IAC racing dataset, \method achieves a \(94.6\%\) F1 score for the \textit{car} class, improving over RGNN's \(88.6\%\), with background recall exceeding \(99.9\%\). This suggests that Doppler routing improves separation between true targets and multipath reflections under different sensing geometries and object dynamics. Fig.~\ref{fig:racing-sample}-right shows the point-wise segmentation output of \method  for the scene shown in the left panel.

\vspace{-10pt}
\section{Ablations and Analysis}
\label{sec:ablations-analysis}
\vspace{-8pt}
\subsection{Component Ablation}
\label{sec:component-ablation}
Table~\ref{tab:detection_components} isolates the effect of the proposed components. DCR provides the dominant structural gain, increasing mAP from \(56.3\%\) to \(59.6\%\) and mF1 from \(76.9\%\) to \(78.3\%\), indicating that Doppler-conditioned message routing improves both detection and segmentation. OCR alone improves mAP from \(56.3\%\) to \(57.3\%\) without increasing the number of parameters, showing that object-level regularization helps align node-wise box predictions; see Fig.~\ref{fig:g3698_consistency} for a qualitative illustration. Combining DCR with OCR gives the best overall performance, reaching \(60.4\%\) mAP and \(79.1\%\) mF1 on the RadarScenes test set. The additional gain from OCR on top of DCR suggests that improved message routing and within-object prediction consistency provide complementary benefits.
\vspace{-10pt}
\subsection{Parallel-Backbone Routing Variant}
\label{sec:parallel-backbone-ablation}
\begin{table}[t]
\centering
\caption{\small Component ablation on the RadarScenes test set.}
\label{tab:detection_components}
\scriptsize
\setlength{\tabcolsep}{3.0pt}
\renewcommand{\arraystretch}{1.05}
\resizebox{\linewidth}{!}{%
\begin{tabular}{lcccccccc}
\toprule
Model variant & Params & AP$_{\mathrm{car}}$ & AP$_{\mathrm{ped}}$ & AP$_{\mathrm{grp}}$ & AP$_{\mathrm{tw}}$ & AP$_{\mathrm{trk}}$ & test mAP & test mF1 \\
\midrule
RGNN~\cite{radargnn2023}
& 1.21M
& $73.5 \pm 0.6$
& $32.7 \pm 2.1$
& $56.2 \pm 3.4$
& $60.0 \pm 0.4$
& $59.4 \pm 3.9$
& $56.3 \pm 1.0$
& $76.9 \pm 0.5$ \\
OCR
& 1.21M
& $73.6 \pm 0.4$
& $34.8 \pm 1.6$
& $56.0 \pm 2.0$
& $61.0 \pm 0.8$
& $61.2 \pm 2.1$
& $57.3 \pm 1.2$
& $77.8 \pm 0.2$ \\
DCR
& 1.46M
& $\mathbf{76.6 \pm 1.0}$
& $38.8 \pm 3.6$
& $59.1 \pm 1.0$
& $63.1 \pm 1.8$
& $60.5 \pm 1.6$
& $59.6 \pm 0.9$
& $78.3 \pm 1.0$ \\
\method
& 1.46M
& $76.4 \pm 0.5$
& $\mathbf{39.6 \pm 3.2}$
& $\mathbf{59.8 \pm 1.6}$
& $\mathbf{63.6 \pm 1.1}$
& $\mathbf{62.9 \pm 2.2}$
& $\mathbf{60.4 \pm 0.5}$
& $\mathbf{79.1 \pm 0.7}$ \\
\bottomrule
\end{tabular}%
} \vspace{-20pt}
\end{table}

We compare the shared-backbone DCR with a heavier Parallel-Backbone Variant (PBV) to test whether the improvement comes from structured Doppler-conditioned modulation rather than from increased capacity alone.
PBV replaces the lightweight correction branch $\boldsymbol{\delta}_{c,ij}^{(\ell)}$ in Eq.~\eqref{eq:coherence-correction} with a second full message MLP, producing an independent parallel pre-message embedding,
   \( \hat{m}_{\mathrm{pre},ij}^{(\ell)} = \hat{\phi}_m^{(\ell)}(z_{ij}^{(\ell)}).\)
The gate $g_{c,ij}^{(\ell)}$ is unchanged. However, instead of using the shared residual formulation in Eq.~\ref{eq:shared-delta-router}, PBV interpolates directly between two complete message embeddings:
\vspace{-10pt}
\begin{equation}
    m_{ij}^{(\ell)} =
    g_{c,ij}^{(\ell)} m_{\mathrm{pre},ij}^{(\ell)}
    +
    \left(1-g_{c,ij}^{(\ell)}\right)
    \hat{m}_{\mathrm{pre},ij}^{(\ell)} .
\end{equation}

\noindent Table~\ref{tab:detection_cognn_compare} shows that this additional capacity does not improve overall performance. PBV achieves \(59.3\%\) test mAP and \(77.8\%\) test mF1, whereas DCR achieves \(59.6\%\) test mAP and \(78.3\%\) test mF1 with fewer parameters (1.46M for DCR vs.\ 1.91M for PBV). These results suggest that the gain from DCR is not simply due to increased model capacity. Instead, the shared-backbone design provides a better capacity--performance trade-off by preserving a common message function for all edges while using the Doppler-conditioned gate to apply relation-specific corrections only when needed.

\begin{table}[t]
\centering
\caption{\small Parallel-backbone Variant (PBV) ablation on the RadarScenes test set.}
\label{tab:detection_cognn_compare}
\scriptsize
\setlength{\tabcolsep}{3.0pt}
\renewcommand{\arraystretch}{1.05}
\resizebox{\linewidth}{!}{%
\begin{tabular}{lcccccccc}
\toprule
Model  & Params & AP$_{\mathrm{car}}$ & AP$_{\mathrm{ped}}$ & AP$_{\mathrm{grp}}$ & AP$_{\mathrm{tw}}$ & AP$_{\mathrm{trk}}$ & test mAP & test mF1 \\
\midrule
PBV
& 1.91M
& $75.8 \pm 0.8$
& $36.7 \pm 1.1$
& $\mathbf{59.5 \pm 2.0}$
& $62.9 \pm 0.6$
& $\mathbf{61.3 \pm 0.9}$
& $59.3 \pm 0.5$
& $77.8 \pm 0.4$ \\
DCR
& \textbf{1.46M}
& $\mathbf{76.6 \pm 1.0}$
& $\mathbf{38.8 \pm 3.6}$
& $59.1 \pm 1.0$
& $\mathbf{63.1 \pm 1.8}$
& $60.5 \pm 1.6$
& $\mathbf{59.6 \pm 0.9}$
& $\mathbf{78.3 \pm 1.0}$ \\
\bottomrule
\end{tabular}
}\vspace{-10pt}
\end{table}

\vspace{-10pt}
\subsection{Generalization Across Graph Architectures}
\label{sec:hybrid-rpgnn-ablation}
\vspace{-5pt}
We compare two high-capacity backbones; the first is a five-layer full-MPNN
architecture with flat input/output dimension of 224. The second is a hybrid architecture, with MPNN layers followed by two RPGNN layers, namely MP-RPGNN. 
For each of them, we evaluate the backbone with and without the two proposed components; DCR and OCR.
Table~\ref{tab:mp-rp-summary} shows that the DCR and OCR improve both full-MPNN and MP-RPGNN 
architectures. For the full-MPNN backbone, adding DCR+OCR increases test mAP from \(58.4\%\) to \(60.9\%\) and test mF1 from \(78.6\%\)
to \(79.4\%\). For the MP-RPGNN backbone, DCR+OCR increases test mAP from \(57.3\%\) to \(60.6\%\) and test mF1 from \(77.0\%\)
to \(79.1\%\). These gains indicate that the proposed priors are not tied to a
single message-passing instantiation, but remain effective when later layers use
the RPGNN update formulation.
The hybrid MP-RPGNN backbone provides a favorable capacity--accuracy trade-off: it achieves performance comparable to the larger full-MPNN backbone while using substantially fewer parameters.
This suggests that the DCR and the OCR recover most of the accuracy of a larger full-MPNN backbone in a more compact hybrid architecture.

\begin{table}[t]
\centering
\caption{Architectures Generalization ablation on the RadarScenes test set.}
\label{tab:mp-rp-summary}
\footnotesize
\setlength{\tabcolsep}{3.5pt}
\renewcommand{\arraystretch}{1.12}
\resizebox{\textwidth}{!}{%
\begin{tabular}{@{}l c l c c c c c c c c@{}}
\toprule
Backbone & DCR+OCR & Architecture & Params & AP$_{\mathrm{car}}$ & AP$_{\mathrm{ped}}$ & AP$_{\mathrm{grp}}$ & AP$_{\mathrm{tw}}$ & AP$_{\mathrm{trk}}$ & test mAP & test mF1 \\
\midrule
Full MPNN
& \ding{55}
& 5$\times$MP @ 224 
& 1.90M
& $74.8 \pm 0.4$
& $35.5 \pm 0.1$
& $59.7 \pm 0.3$
& $62.7 \pm 0.9$
& $59.4 \pm 1.7$
& $58.4 \pm 0.6$
& $78.6 \pm 0.7$ \\
Full MPNN
& \ding{51}
& 5$\times$MP @ 224 
& 2.21M
& $\mathbf{76.7 \pm 0.5}$
& $\mathbf{40.2 \pm 0.7}$
& $\mathbf{60.7 \pm 0.3}$
& $\mathbf{64.8 \pm 1.0}$
& $\mathbf{61.8 \pm 1.6}$
& $\mathbf{60.9 \pm 0.2}$
& $\mathbf{79.4 \pm 0.7}$ \\
\midrule
MP-RPGNN
& \ding{55}
& 3$\times$MP + 2$\times$RP 
& 1.20M
& $74.3 \pm 0.5$
& $33.6 \pm 0.3$
& $57.2 \pm 1.4$
& $63.2 \pm 1.0$
& $58.2 \pm 0.3$
& $57.3 \pm 0.6$
& $77.0 \pm 0.4$ \\
MP-RPGNN
& \ding{51}
& 3$\times$MP + 2$\times$RP  
& 1.39M
& $\mathbf{77.2 \pm 0.1}$
& $\mathbf{38.3 \pm 2.5}$
& $\mathbf{60.5 \pm 1.5}$
& $\mathbf{65.4 \pm 0.2}$
& $\mathbf{61.5 \pm 0.5}$
& $\mathbf{60.6 \pm 0.7}$
& $\mathbf{79.1 \pm 0.2}$ \\
\bottomrule
\end{tabular}%
}\vspace{-5pt}
\end{table}
\vspace{-10pt}
\subsection{OCR Analysis}
\label{sec:consistency_analysis}
\begin{figure}[t]
    \centering
    \begin{subfigure}[t]{0.49\textwidth}
        \centering
        \includegraphics[scale=0.7]{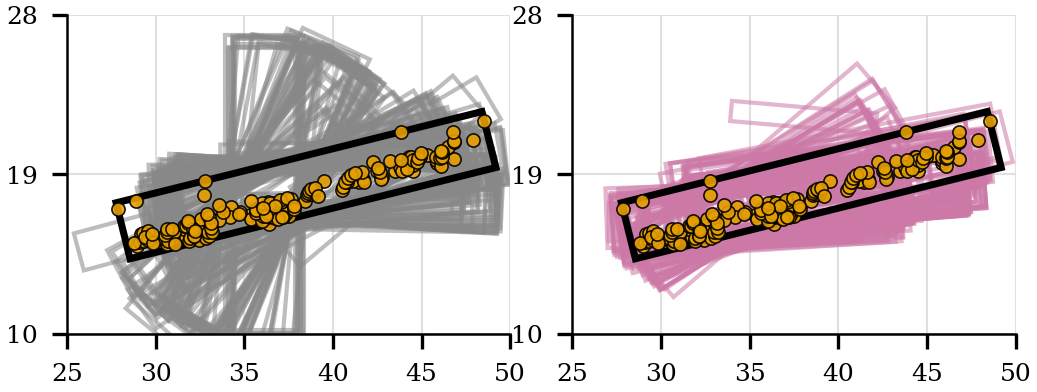}\vspace{-5pt}
        \caption{Large vehicle.}
        \label{fig:g3698_lv}
    \end{subfigure}
    \hfill
    \begin{subfigure}[t]{0.49\textwidth}
        \centering
        \includegraphics[scale=0.7]{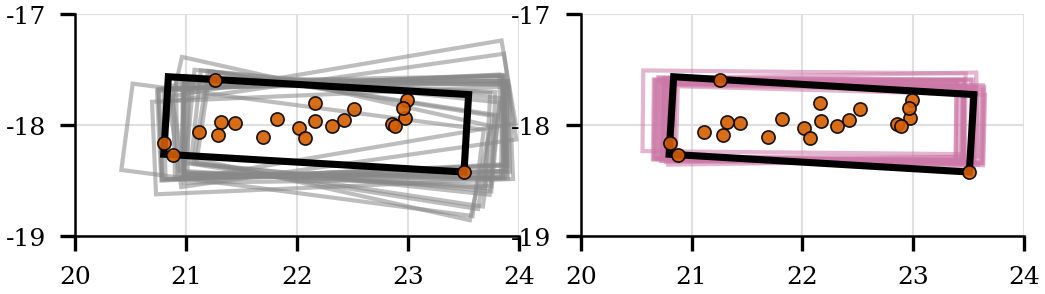}\vspace{-5pt}
        \caption{Pedestrian.}
        \label{fig:g3698_ped}
    \end{subfigure} \vspace{-10pt}
    \caption{ \small Qualitative comparison of prediction consistency for two object classes.
    Baseline box predictions are shown in gray, while \method predictions are shown
    in magenta. GT box is shown in black and radar points are overlaid in
    orange.
    }
    \label{fig:g3698_consistency}\vspace{-11pt}
\end{figure}

\vspace{-5pt}
Figure~\ref{fig:g3698_consistency} qualitatively illustrates the effect of the OCR loss, \method produces box hypotheses that are more mutually consistent around the reference object.  
This behavior is quantified in Fig.~\ref{fig:object_var}, where RGNN has a mean object-level box variance of \(0.176\), the OCR reduces this variance to \(0.141\), corresponding to a
\(19.8\%\) reduction. Combining OCR with the DCR, \method, achieves the lowest variance, \(0.128\), corresponding to a \(26.9\%\) reduction relative to RGNN.
\vspace{-10pt}
\subsection{Hyper-parameters Sensitivity}
\label{sec:sensitivity}
\begin{figure*}[t]
    \centering
    \begin{minipage}[t]{0.40\textwidth}
        \centering
        \includegraphics[width=\linewidth]
            {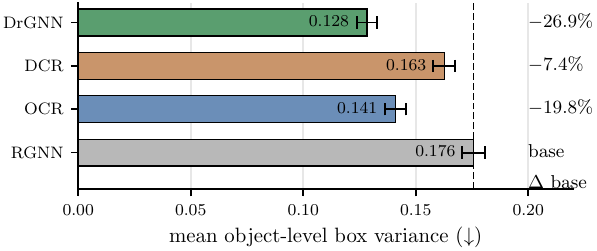}
        \vspace{-20pt}
        \captionof{figure}{\small Object-level Variance.}
        \label{fig:object_var}
    \end{minipage}
    \hfill
    \begin{minipage}[t]{0.59\textwidth}
        \centering
        \begin{subfigure}[t]{0.49\linewidth}
            \centering
            \includegraphics[width=\linewidth]
                {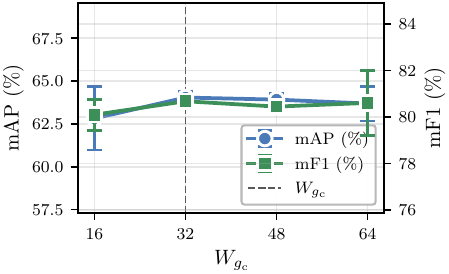}
            \vspace{-5pt}
            \label{fig:gate_width_sweep}
        \end{subfigure}
        \hfill
        \begin{subfigure}[t]{0.49\linewidth}
            \centering
            \includegraphics[width=\linewidth]
                {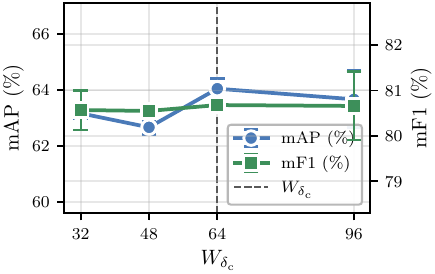}
            \vspace{-5pt}
            \label{fig:delta_width_sweep}
        \end{subfigure}
        \vspace{-20pt}
        \captionof{figure}{\small Sensitivity of \method to hyper-parameters.}
        \label{fig:num_hidden}
    \end{minipage}
    \vspace{-20pt}
\end{figure*}

\vspace{-5pt}
Fig.~\ref{fig:num_hidden} evaluates the hidden widths of the gate
\(W_{g_c}\) and correction branch \(W_{\delta_c}\). The router is not overly sensitive
to a single width choice, but moderate widths provide the best
accuracy--capacity trade-off. We use \(W_{g_c}=32\) and \(W_{\delta_c}=64\)
which give the best {validation mAP (\(64.0 \pm 0.4\%\)) and mF1 (\(80.7 \pm 0.1\%\))} with fewer parameters than wider gates. {
For the consistency weight \(\gamma\), validation performance is flat across \(\gamma\in[0.10,0.15]\) (within error bars); we fix \(\gamma=0.10\). These validation-selected settings yield the reported \(60.4\%\) test mAP and \(79.1\%\) test mF1.}

\vspace{-10pt}
\subsection{Limitations and Future Work}
\label{sec:limitations}
\vspace{-5pt}
{DCR relies on ego-motion-compensated relative velocities and is therefore sensitive to ego-state errors such as speed, yaw, or slip. Inaccurate compensation can misroute messages, suppressing valid object features or propagating clutter. 
{We also note that only the product \((1-g_{c,ij}^{(\ell)})\,\boldsymbol{\delta}_{c,ij}^{(\ell)}\) enters the message, so the gate is identifiable only jointly with the correction magnitude; the gate visualizations are therefore illustrative rather than a strict decomposition of motion coherence.} 
Future work will study routing robust to ego-motion uncertainty. The racing adaptation is currently limited to single-opponent foreground/background perception, leaving multi-agent racing for future work.}
\vspace{-10pt}
\section{Conclusion}
\label{sec:conclusion}
\vspace{-10pt}
{We presented \method, a Doppler-aware radar GNN that uses relative velocity as an edge-level structural prior. DCR modulates message passing through a shared backbone and lightweight correction branch, while OCR encourages same-object radar points to predict consistent absolute boxes. On RadarScenes, \method improves detection and segmentation over RGNN, especially for sparse vulnerable-road-user classes, and ablations show that the shared-correction design is more parameter-efficient than the parallel-backbone variant. Fine-tuning on racing dataset further demonstrates transfer to high-speed, multipath-rich conditions. Overall, physically grounded routing improves radar perception while preserving sparse graph representations.}
\vspace{-10pt}

\section{Acknowledgment}
\label{sec:conclusion}
\vspace{-10pt}
{We thank the IU Luddy Autonomous Racing Team and Indy Autonomous Challenge team for their support during the racing dataset collection.}
\bibliographystyle{spmpsci}
\bibliography{references}
\end{document}